\documentclass[preprint,12pt]{elsarticle}
\usepackage{url}
\usepackage{float}
\usepackage{placeins}
\usepackage[utf8]{inputenc}
\usepackage{textcomp}
\usepackage{newunicodechar}
\newunicodechar{−}{\textminus}
\usepackage[normalem]{ulem}

\usepackage[numbers]{natbib}

\usepackage[dvipsnames]{xcolor}
\usepackage{csquotes}
\usepackage{comment}
\usepackage{animate}
\usepackage{caption}
\usepackage{subcaption}

\usepackage[byauthor]{credits}

\usepackage{textcomp}
\usepackage{booktabs}
\usepackage{array}

\usepackage{hyperref}
\usepackage{graphicx} 
\usepackage{booktabs} 
\usepackage{adjustbox}
\usepackage{amsmath}
\usepackage{amsfonts}
\usepackage{mathtools}
\usepackage{xurl}
\usepackage{hyperref}

\def\tsc#1{\csdef{#1}{\textsc{\lowercase{#1}}\xspace}}
\tsc{WGM}
\tsc{QE}

\newcommand{\inred}[1]{\textcolor{black}{#1}}

\newcommand{\R}{\mathbb R}
\newcommand{\U}{\boldsymbol U}
\newcommand{\F}{\boldsymbol F}
\newcommand{\one}{\boldsymbol 1}
\newcommand{\Id}{\mathrm I}
\newcommand{\norminf}[1]{\lVert#1\rVert_\infty}

\newtheorem{proposition}{Proposition}
\newproof{proof}{Proof}

\begin{document}
\let\WriteBookmarks\relax
\setlength{\textfloatsep}{3pt}
\setlength{\intextsep}{3pt}

\title{A Simulation-Driven Attention U-Net Framework for Spatiotemporal Breast Tumor Growth Prediction Using CBIS-DDSM Dataset}  

\author[1]{Sobia Dastgeer}

\ead{sobia.dastgeer@mif.stud.vu.lt}
\author[2]{Askold Vilkha}
\ead{askoldvilkha@gmail.com}
\author[1]{Povilas Treigys}
\ead{povilas.treigys@mif.vu.lt}
\author[3]{Elías Carú Acevedo}
\ead{elias.caru.a@gmail.com}
\author[3]{Judit Muñoz-Matute}
\ead{judith.munozmatute@gmail.com}
\author[2]{Maciej Paszynski}
\ead{maciej.paszynski@agh.edu.pl}
\affiliation[1]{organization={Institute of Data Science and Digital Technologies, Vilnius University},
                addressline={\\Akademijos st. 4}, 
                postcode={LT-08412},
                postcodesep={},
                city={Vilnius},
                country={Lithuania}}
\affiliation[2]{organization={Faculty of Computer Science, AGH University of Krakow},
                addressline={\\al. Adama Mickiewicza 30}, 
                postcode={30-059}, 
                postcodesep={}, 
                city={Kraków},
                country={Poland}}
\affiliation[3]{organization={Basque Center for Applied Mathematics},
                addressline={\\Alameda de Mazarredo 14}, 
                postcode={48009}, 
                postcodesep={}, 
                city={Bilbao},
                country={Spain}}
\begin{abstract}
Breast cancer (BC) remains one of the leading causes of cancer-related mortality among women. Breast tumors that grow quickly are more likely to metastasize to other organs of the body, highlighting the urgent need for precise tumor growth prediction to enable earlier diagnosis and timely intervention. Predicting tumor growth dynamics can improve the chances of detecting this spread before it progresses. This study investigates breast tumor growth through computational modeling based on the \inred{Fisher--KPP} reaction diffusion (R-D) equation, parameterized by the tumor cell proliferation rate ($\rho$) and the diffusion coefficient ($D$). We propose a simulation-driven deep learning framework in which the Fisher-KPP reaction diffusion equation is used to generate the breast tumor concentration maps and then these maps are used to train and evaluate a modified Attention U-Net for predicting spatiotemporal breast tumor growth based on specified model parameters and temporal information. We also employed \inred{layer class activation mapping (LayerCAM)}  to visualize the decision making process of the proposed deep learning model, identifying the specific image regions that contributed most to its predictions. A comparative analysis between these LayerCAM derived regions and the ground truth confirmed that the model attends to relevant areas, providing interpretable evidence to support clinical decision making process. The findings indicate that precise modeling of tumor dynamics enhances the prediction of tumor progression and therapeutic response, advancing personalized treatment approaches and improving clinical outcomes.
\end{abstract}


\maketitle
\section{Introduction}
Breast cancer is the most frequently diagnosed cancer among women worldwide and remains one of the leading causes of cancer related mortality  \cite{abunasser2022breast}. In 2024, around 2.4 million women were diagnosed as having breast cancer and 694,000 deaths were reported globally \cite{sung2026global}. Breast cancer mortality rates \inred{among females in the United States declined steadily from 1989 to 2023}, with an overall \inred{decrease} of 44\%, primarily due to improvements in early detection, increased awareness and advancements in treatment strategies \cite{ACS2026}. Breast cancer arises as a result of abnormal cells in breast tissue proliferating uncontrollably, leading to the development of a tumor \cite{shahid2025breast}. Rapidly growing breast tumors have a higher risk of invading surrounding tissues and metastasizing to distant organs, making timely and accurate prediction of tumor growth essential for early intervention, effective treatment planning, and improved patient outcomes. 
Mathematical models have been employed to  analyze tumor growth dynamics and spatial progression \cite{unni2019mathematical, mensah2025modeling}. Numerous experiments and investigations have been examined based on reaction-diffusion systems on tumor cell dynamics, particularly in the context of tumor growth and invasive spread \cite{pabisz2025concurrency}. The Fisher equation represents a particular case of reaction diffusion equation and \inred{was introduced} in 1937 by \cite{fisher1937wave}, and then investigated by \inred{Kolmogorov et al. \cite{kolmogorov1937study} in the same year}. \inred{Fisher--KPP} is a widely used nonlinear partial differential equation (PDE) that describes the spatial and temporal evolution of advantageous gene, species, and other spreading processes across space over time \cite{dangal2025space}. This study specifically focuses on the breast cancer tumor growth, where the \inred{Fisher-KPP} equation is used to simulate breast tumor progression and reproduce realistic spatiotemporal growth patterns across different time intervals with a fixed proliferation rate. Beyond its theoretical value, computational modeling of tumor evolution has direct clinical implications. Therefore, computer simulations of breast tumor development hold significant value in diagnosis, treatment planning, and surgical contexts. Such simulations serve multiple purposes. First, they allow clinicians to generate visual projections of tumor progression for patient education and counseling. Second, they provide valuable information on the direction of breast tumor expansion, assisting surgeons in the precise determination of surgical excision margins. 
Mathematical models are often limited in their ability to capture the complexity and variability observed in real cancer progression. Spatiotemporal tumor growth models based on \inred{PDEs} offer a powerful way to describe how tumors evolve, capturing both diffusion and proliferation effects \cite{papadogiorgaki2013visualization}. However, solving these PDE based models numerically, using finite difference schemes remains computationally demanding, especially when the same simulation needs to be run repeatedly to support prediction and clinical decision-making \cite{mohammad2022pde}. Artificial Intelligence (AI), particularly Deep Learning (DL), has demonstrated remarkable potential to enhance prognostic accuracy by learning complex patterns from medical imaging \cite{dastgeer2025llms}. In recent years, DL models have provided alternatives to computationally expensive numerical simulations by learning the underlying tumor growth dynamics and providing accurate predictions of future tumor evolution.
To address these limitations, this study uses a mathematical breast tumor simulation model based on \inred{Fisher--KPP} to generate breast tumor concentration maps using mammograms from the CBIS-DDSM (Curated Breast Imaging Subset of the Digital Database for Screening Mammography)  dataset \cite{sawyer2016curated}, and then we train a modified Attention U-Net for predicting future spatiotemporal breast tumor growth using mammograms from the CBIS-DDSM \inred{dataset, concentration} maps generated from a \inred{Fisher--KPP} equation and other parameters. Although AI, particularly DL models has  shown significant potential for automated breast cancer diagnosis, its clinical adoption remains challenging due to a lack of interpretability \cite{saharan2025deep}. Explainable AI (XAI) aims to enhance the transparency and interpretability of AI models, potentially improving the adoption of AI-assisted diagnosis in clinical practice. To better understand the proposed  Attention U-Net framework decision making process of predicted tumor-concentration maps, a visual interpretability analysis was performed using Layer-wise Class Activation Mapping (LayerCAM). LayerCAM \inred{demonstrates} the spatial regions that contributed most strongly to the model’s predicted breast tumor concentration maps. 
The core \inred{contributions} of this study are:
\begin{itemize} 
\item A simulation driven learning framework is proposed in which \inred{Fisher--KPP} model is used to generate the breast tumor spatiotemporal concentration maps based on mammography images, tumor location, temporal information, proliferation rate, and diffusion coefficient.
\item The Attention U-Net model generates breast tumor spatiotemporal concentration maps without repeated numerical simulations, providing a computationally efficient data driven alternative.
\end{itemize}
\section{Methodology}
\subsection{Dataset Preprocessing for Fisher-KPP Breast tumor simulation model}
The mammography dataset used in this study was CBIS-DDSM which is originally available in DICOM format. For this study the JPEG version of the dataset was obtained from  \inred{ Kaggle \cite{kaggle_cbis_ddsm}}. Four case description \texttt{.csv} files
(\texttt{calc\_case\_description\_train\_set},
\texttt{calc\_case\_description\_test\_set},
\texttt{mass\_case\_description\_train\_set},
\texttt{mass\_case\_description\_test\_set}) 
together with \texttt{dicom\_info.csv} were used to identify and retrieve the corresponding mammography images. Only \texttt{BENIGN} and \texttt{BENIGN\_WITHOUT\_CALLBACK} left-breast mammograms were selected for this study. After removing duplicate records, 1,050 images from 490 unique patients remained. To prevent data leakage, a patient-wise 80:20 split was performed, resulting in \inred{858 images from 392 patients for training and 192 images from 98 patients} for testing. During image extraction, we found 77 training images and 31 testing images could not be processed due to missing or incomplete records and were therefore excluded from further analysis. As a result, the final dataset contained 781 training images and 161 testing images. To analyze the distribution of image dimensions  in the training and testing dataset we calculated the mean, median and standard deviation of the image width and height and \inred{plotted the corresponding histograms.} This analysis was performed to understand the dimension of the original dataset to support the selection of appropriate resizing resolution of a dataset used for further analysis.\newline
After dataset dimension visualizations, all images were preprocessed to obtain a standardized input for the breast tumor growth simulation model. In data preprocessing, first, we converted all images into an 8-bit pixel format to maintain the intensity range of all images between 0 and 255. Then, we applied Gaussian blur to remove noise and unwanted sharp pixels. After that, we applied intensity thresholding to differentiate the bright pixels from the background, generated a binary mask of the image. We applied edge removal from the top, bottom, right, and left sides to separate the white objects from the background or text markers in the mask. After that, we applied morphological opening and closing to detect the largest object in the mask, which is the breast region. The generated binary mask was then applied to the original mammogram to retain only the breast region keeping pixel values where the mask value was 255 and \inred{all other pixel values} were set to 0. To maintain the consistent breast orientation across all images and corresponding masks we applied orientation correction whenever needed. After orientation and artifact removal, the refined binary mask was reapplied to the mammogram to extract the breast region. From the non-zero pixels of the refined mask, the smallest bounding box around the breast \inred{was} created, and a 2\% margin was added to prevent excessively tight cropping. The cropped images and their corresponding masks were resized to the three resolutions : \(192 \times 192\),  
\(224 \times224\) and \(256 \times 256\) by adding zero padding where required. During resizing the original aspect ratio was preserved by applying the same scaling factor to both width and height of the cropped image to prevent \inred{geometric distortion of the breast}. Several metrics were employed to assess image quality: the Structural Similarity Index Measure (SSIM), Peak Signal-to-Noise Ratio (PSNR), Mean Absolute Error (MAE), Pearson Correlation Coefficient (PCC), Dice Coefficient (DC), Intersection over Union (IoU), and Area Error (AE). Based on these evaluation metrics comparing the resized image with the corresponding cropped images, \(256 \times 256\) is the most suitable resolution for the breast tumor simulation model. The \( 256\times 256\) resolution proved to be the optimal choice, as higher values of SSIM, PSNR, PC, DC, and IoU indicate the better preservation of image characteristics while lower MAE \inred{indicates less} distortion with the corresponding original cropped image. The \( 256\times 256\) resolution  achieved the highest SSIM (0.884979), PSNR (28.508 dB), and Pearson correlation (0.95), and the minimal MAE (3.6439), this resolution confirming the best preservation in terms of structural integrity, intensity accuracy, and overall image quality after resizing. Table \ref{resolution_comparison} presents the overall evaluation metrics that support the selection of  best candidate resolution for further analysis.
\begin{table}[ht]
\centering
\caption{Image quality metrics obtained for different candidate image resolutions from training dataset.}
\label{resolution_comparison}
\resizebox{\textwidth}{!}{
\begin{tabular}{lccccccc}
\hline
\textbf{Resolution} &
\textbf{SSIM} &
\textbf{PSNR (dB)} &
\textbf{MAE} &
\textbf{Pearson Corr.} &
\textbf{Dice} &
\textbf{IoU} &
\textbf{Area Error (\%)} \\
\hline
192$\times$192 &
0.878771 &
26.711139 &
4.385516 &
0.933598 &
0.987961 &
0.976258 &
0.691907 \\

224$\times$224 &
0.881069 &
26.783060 &
4.126186 &
0.937864 &
0.989388 &
0.979033 &
\textbf{0.578203} \\

256$\times$256 &
\textbf{0.884979} &
\textbf{28.508144} &
\textbf{3.643913} &
\textbf{0.952584} &
\textbf{0.991111} &
\textbf{0.982406} &
0.580010 \\
\hline
\end{tabular}
}
\end{table}
\begin{figure}
    \centering
    \includegraphics[
        width=\textwidth,
        keepaspectratio
    ]{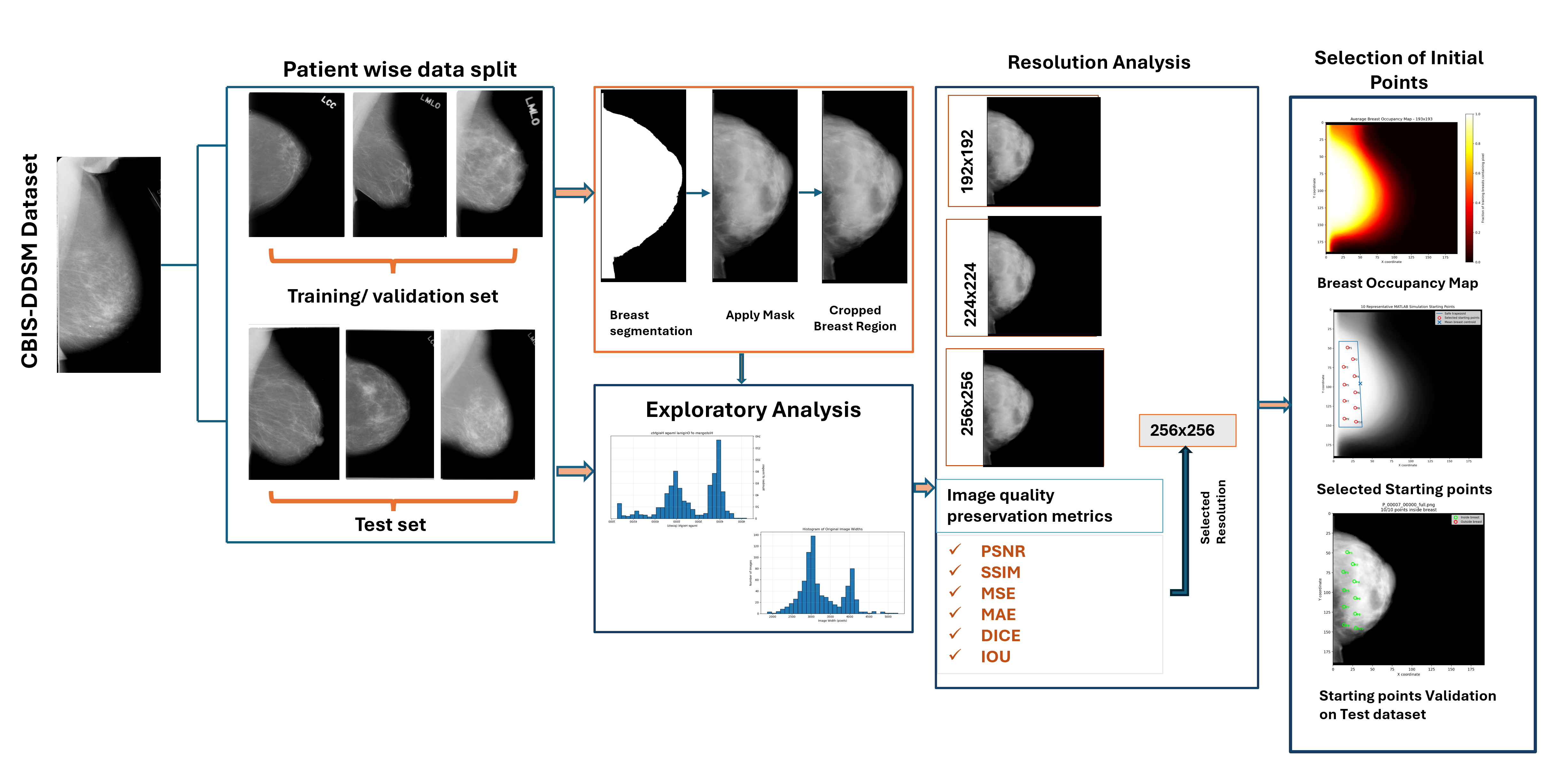}
    \caption{Visual representation of the preprocessing steps applied to mammography images.}
    \label{fig1preprocessing}
\end{figure}
Figure \ref{fig1preprocessing} shows the data preprocessing workflow. To select the starting points on the chosen image resolution of \(256 \times 256\), an average breast occupancy map was computed from the corresponding breast masks using an 80\% occupancy threshold. After identifying the common breast region, 20\% of the region was excluded from both the top and bottom to define a safer trapezoidal region within the breast mask. A 5\% pixel margin was excluded from both the left and right sides of the trapezoidal region to ensure that the selected points remained within the safest portion of the breast region. K-means clustering was applied to the valid pixels within the safe breast region to identify ten representative starting points. Figure \ref{occupancymap} shows the occupancy map and overlay of ten starting points in the trapezoidal region within the breast and these starting points will be used in mathematical modeling to indicate the initial tumor location.
\begin{figure}
    \centering
    \includegraphics[
        width=\textwidth,
        keepaspectratio
    ]{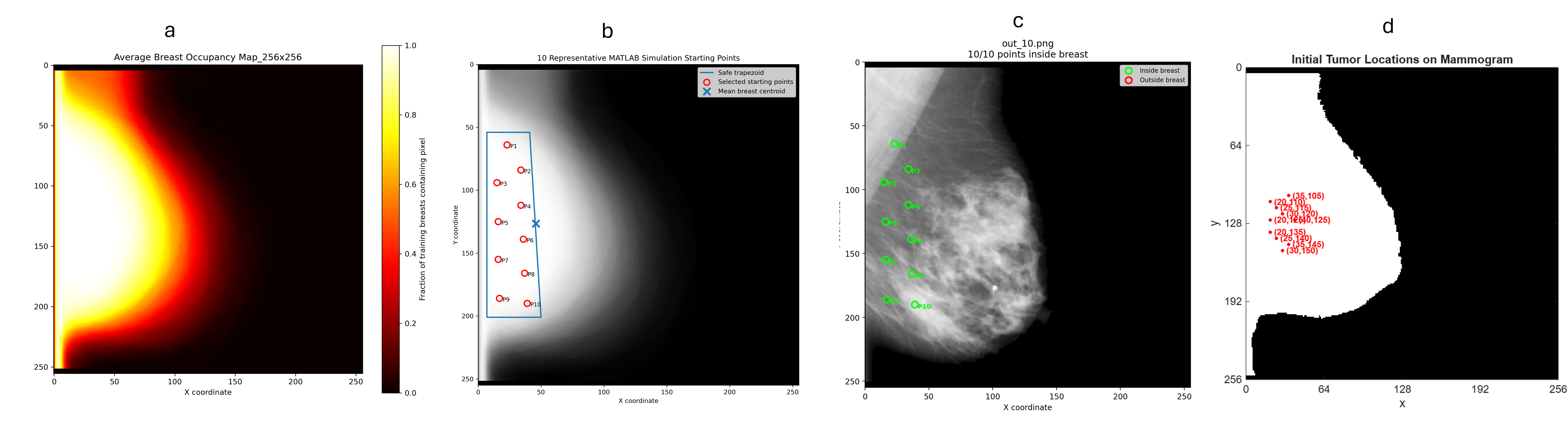}
    \caption{Breast-region occupancy map and selection of ten starting points. (a) Average breast-occupancy map, (b) safe trapezoidal region with k-means-selected starting points (c) verification of all selected points on a representative mammogram (d) visualization of ten initial locations (x-y coordinates) used in Fisher-KPP breast tumor simulation model}
    \label{occupancymap}
\end{figure}

\section{Fisher--KPP breast tumor simulation model}
\label{sec:ei-simulation}

\subsection{Mathematical model and numerical approximation}
\label{subsec:ei-method}
\noindent We use the Fisher--KPP equation to generate tumor concentration maps from the preprocessed mammograms. The diffusion coefficient $D$ depends on image intensity, whereas the proliferation rate is fixed at $\rho=0.025\,\mathrm{day}^{-1}$. We discretize the equation in space by finite differences and in time by exponential Euler~\cite{Hochbruck_Ostermann_2010}. Exponential integrators have also been used for image-based tumor growth~\cite{PABISZ2025102493} and multiscale parabolic problems \inred{~\cite{CONTRERAS2023112014}}.

\subsubsection{The Fisher--KPP model}
\label{subsubsec:ei-model}
\noindent Let $\Omega\subset\R^2$ be a bounded Lipschitz domain and let $u(\boldsymbol z,t)$ denote the dimensionless tumor concentration at $\boldsymbol z\in\Omega$ and time $t$. We consider
\begin{equation}
\begin{aligned}
 \partial_tu&=\nabla\!\cdot(D\nabla u)+\rho u(1-u)
       &&\text{in }\Omega\times(t_0,T),\\
 (D\nabla u)\cdot\boldsymbol n&=0
       &&\text{on }\partial\Omega\times(t_0,T),\\
 u(\cdot,t_0)&=u_0 &&\text{in }\Omega,
\end{aligned}
\label{eq:ei-pde}
\end{equation}
where $t_0<T$, $\boldsymbol n$ is the outward unit normal, and $D\in L^\infty(\Omega)$ is independent of time and nonnegative almost everywhere. The reaction vanishes at $u=0$ and $u=1$; the latter is the carrying capacity of the model. For the initial location $(x,y)$ used in the network inputs, a Gaussian initial profile has the form $u_0(\boldsymbol z)=a\exp(-\kappa\|\boldsymbol z-(x,y)\|_2^2)$, with $a,\kappa>0$. Its amplitude is bounded by one when $a\leq1$. The grayscale values $I_{ij}\in\{0,\ldots,255\}$ define
\begin{equation}
 D_{ij}=d(I_{ij}),\qquad
 d(I)=\begin{cases}
 0,&I=0,\\
 I/1000,&0<I\leq110,\\
 (I-100)/100,&110<I\leq255.
 \end{cases}
\label{eq:ei-diffusion}
\end{equation}
This gives $0\leq D_{ij}\leq1.55$. The units of $D$ are length squared per day, so physical distances require a calibrated image scale. We consider the weak formulation of \eqref{eq:ei-pde}. Let $V=H^1(\Omega)$ and $H=L^2(\Omega)$. For a weak solution $u\in L^\infty(\Omega\times(t_0,T))$ with $u\in L^2(t_0,T;V)$ and
$\partial_tu\in L^2(t_0,T;V')$, it reads
\begin{equation}
 \langle\partial_tu,v\rangle_{V',V}
 +\int_\Omega D\nabla u\cdot\nabla v\,d\boldsymbol z
 =\int_\Omega\rho u(1-u)v\,d\boldsymbol z,
 \qquad v\in V,
\label{eq:ei-weak}
\end{equation}
for almost every $t$, with $u(t_0)=u_0$ in $H$. Here $V'$ is the dual of $V$. For sufficiently regular solutions, multiplying \eqref{eq:ei-pde} by $v\in V$ and integrating by parts, using the zero-flux boundary condition, yields
\eqref{eq:ei-weak}.
Taking $v=1$ and using $\nabla1=0$, we obtain, for almost every $t$,
\[
 \frac{d}{dt}\int_\Omega u\,d\boldsymbol z
 =
 \rho\int_\Omega u(1-u)\,d\boldsymbol z.
\]
Thus, the total mass changes only through the reaction term.

\subsubsection{Spatial discretization and exponential Euler}
\label{subsubsec:ei-discretization}
\noindent Let $\U(t)\in\R^N$ contain the concentrations at the grid nodes. The spatial discretization gives
\begin{equation}
 \dot\U=L\U+\F(\U),\qquad
 F_k(\U)=\rho U_k(1-U_k),\quad k=1,\ldots,N,
 \qquad \U(t_0)=\U_0.
\label{eq:ei-ode}
\end{equation}
On a Cartesian grid with spacings $h_x,h_y>0$, the interior rows of $L$ are
\begin{equation}
\begin{aligned}
 (L\U)_{ij}={}&
 \frac{D_{i+1,j}(U_{i+1,j}-U_{ij})-D_{ij}(U_{ij}-U_{i-1,j})}{h_x^2}\\
 &+\frac{D_{i,j+1}(U_{i,j+1}-U_{ij})-D_{ij}(U_{ij}-U_{i,j-1})}{h_y^2}.
\end{aligned}
\label{eq:ei-stencil}
\end{equation}
In practice, we set the outer boundary rows of $L$ to zero, so these nodes evolve by reaction alone. This boundary treatment is not, in general, a conservative discretization of the no-flux condition. Nevertheless, the resulting matrix satisfies
\begin{equation}
 L_{k\ell}\geq0\quad(k\ne\ell),\qquad L\one=0.
\label{eq:ei-generator}
\end{equation}
Here $\one=(1,\ldots,1)^T$. The temporal error estimate below uses only these properties of the spatial matrix. For the time discretization, we write $A=-L$. Let $t_0<\cdots<t_{N_t}=T$ and $\tau_n=t_{n+1}-t_n$. Differentiating $e^{-sL}\U(t_n+s)$ and integrating from $0$ to $\tau_n$ yields
\begin{equation}
 \U(t_{n+1})=e^{\tau_nL}\U(t_n)
 +\int_0^{\tau_n}e^{(\tau_n-s)L}\F(\U(t_n+s))\,ds.
\label{eq:ei-voc}
\end{equation}
Define
\begin{equation}
 \varphi_1(Z)=\sum_{m=0}^{\infty}\frac{Z^m}{(m+1)!}
             =\int_0^1e^{(1-s)Z}\,ds.
\label{eq:ei-phi}
\end{equation}
The second equality follows by integrating the exponential series. The series also gives $Z\varphi_1(Z)=e^Z-\Id$ and $\varphi_1(0)=\Id$. Approximating the reaction in~\eqref{eq:ei-voc} by its value at $\U^n\approx\U(t_n)$ gives exponential Euler:
\begin{equation}
 \U^{n+1}=e^{\tau_nL}\U^n+\tau_n\varphi_1(\tau_nL)\F(\U^n)
 =\U^n+\tau_n\varphi_1(-\tau_nA)
       \bigl(\F(\U^n)-A\U^n\bigr).
\label{eq:ei-euler}
\end{equation}
The formula is well defined even when $A$ is singular. It integrates the linear diffusion equation exactly when the matrix exponential is evaluated exactly. To evaluate the matrix function, set $b_n=L\U^n+\F(\U^n)$ and use
\begin{equation}
 B_n=\begin{pmatrix}\tau_nL&b_n\\0^T&0\end{pmatrix},\qquad
 e^{B_n}e_{N+1}
 =\begin{pmatrix}\varphi_1(\tau_nL)b_n\\1\end{pmatrix}.
\label{eq:ei-action}
\end{equation}
Here $e_{N+1}$ is the last coordinate vector. The identity follows from $B_n^me_{N+1}=((\tau_nL)^{m-1}b_n,0)^T$ for $m\geq1$. The exponential action is computed by scaling and truncated Taylor series~\cite{doi:10.1137/100788860}, using sparse matrix--vector products. The first $N$ entries are then multiplied by $\tau_n$ and added to $\U^n$. The internal scaling does not update the nonlinear reaction.

\subsubsection{Temporal accuracy and simulation output}
\label{subsubsec:ei-error}
\noindent Let $\norminf{\cdot}$ denote the vector maximum norm and its induced matrix norm. Under~\eqref{eq:ei-generator},
\begin{equation}
 e^{sL}\geq0,\qquad e^{sL}\one=\one,\qquad
 \norminf{e^{sL}}=1\quad(s\geq0).
\label{eq:ei-contraction}
\end{equation}
Indeed, for $\gamma>\max_k(-L_{kk})$, the matrix $P=\Id+L/\gamma$ has nonnegative entries and unit row sums. The expansion $e^{sL}=e^{-\gamma s}\sum_{m\geq0}(\gamma s)^mP^m/m!$ therefore proves~\eqref{eq:ei-contraction}. It also follows that $\norminf{\tau\varphi_1(\tau L)}\leq\tau$.

\begin{proposition}[Temporal error]
\label{prop:ei-error}
Fix the spatial grid and assume~\eqref{eq:ei-generator}. Set $\tau_{\max}=\max_{0\leq n<N_t}\tau_n$. Suppose that $\U(t)\in[-R,R]^N$ for $t\in[t_0,T]$ and $\U^n\in[-R,R]^N$ for $0\leq n\leq N_t$, where $R>0$ is independent of the time partition. For $\rho\geq0$, set
\[
 K_R=\rho(1+2R),\qquad
 B_R=R\norminf{L}+\rho R(1+R),\qquad
 C_R=K_RB_R.
\]
Let $\Psi_\tau$ be the exponential Euler map
in~\eqref{eq:ei-euler}. If
$\U^{n+1}=\Psi_{\tau_n}(\U^n)+\eta_n$ with
$\norminf{\eta_n}\leq\varepsilon_n$, then, for $0\leq n\leq N_t$,
\begin{equation}
 E_n\leq e^{K_R(t_n-t_0)}
 \left(
 E_0+\frac{C_R}{2}(t_n-t_0)\tau_{\max}
       +\sum_{j=0}^{n-1}\varepsilon_j
 \right),
 \qquad
 E_n=\norminf{\U(t_n)-\U^n}.
 \label{eq:ei-error}
\end{equation}
\end{proposition}

\begin{proof}
For $\boldsymbol v,\boldsymbol w\in[-R,R]^N$, the identity
$F_k(\boldsymbol v)-F_k(\boldsymbol w)
=\rho(v_k-w_k)(1-v_k-w_k)$ gives
\[
 \norminf{\F(\boldsymbol v)-\F(\boldsymbol w)}
 \leq K_R\norminf{\boldsymbol v-\boldsymbol w}.
\]
Using~\eqref{eq:ei-euler},
$\tau\varphi_1(\tau L)=\int_0^\tau e^{(\tau-s)L}\,ds$,
and~\eqref{eq:ei-contraction}, we obtain
\begin{equation}
 \begin{aligned}
 \norminf{\Psi_\tau(\boldsymbol v)
              -\Psi_\tau(\boldsymbol w)}
 &\leq
 \norminf{\boldsymbol v-\boldsymbol w}
 +\int_0^\tau
   \norminf{\F(\boldsymbol v)-\F(\boldsymbol w)}\,ds\\
 &\leq
 (1+K_R\tau)\norminf{\boldsymbol v-\boldsymbol w}.
 \end{aligned}
 \label{eq:ei-step-stability}
\end{equation}
To estimate the local error, first note that~\eqref{eq:ei-ode} gives
\[
 \norminf{\dot\U(t)}
 \leq \norminf{L}\norminf{\U(t)}
      +\norminf{\F(\U(t))}
 \leq B_R.
\]
By the fundamental theorem of calculus, for $0\leq s\leq\tau_n$,
\[
 \norminf{\F(\U(t_n+s))-\F(\U(t_n))}
 \leq K_R\int_{t_n}^{t_n+s}
                \norminf{\dot\U(r)}\,dr
 \leq C_Rs.
\]
Define $d_n=\U(t_{n+1})-\Psi_{\tau_n}(\U(t_n))$. The variation-of-constants formula~\eqref{eq:ei-voc} and the preceding estimate yield
\begin{equation}
\begin{aligned}
 d_n&=
 \int_0^{\tau_n}e^{(\tau_n-s)L}
 \bigl[\F(\U(t_n+s))-\F(\U(t_n))\bigr]\,ds,\\
 \norminf{d_n}
 &\leq\int_0^{\tau_n}C_Rs\,ds
 =\frac{C_R}{2}\tau_n^2.
\end{aligned}
 \label{eq:ei-local-defect}
\end{equation}
Subtracting the computed step from
$\U(t_{n+1})=\Psi_{\tau_n}(\U(t_n))+d_n$ and using~\eqref{eq:ei-step-stability}--\eqref{eq:ei-local-defect} gives
\[
 E_{n+1}
 \leq(1+K_R\tau_n)E_n
      +\frac{C_R}{2}\tau_n^2+\varepsilon_n.
\]
Iterating this inequality and using $1+K_R\tau_j\leq e^{K_R\tau_j}$, we obtain
\[
 E_n
 \leq e^{K_R(t_n-t_0)}E_0+
 \sum_{j=0}^{n-1}
 e^{K_R(t_n-t_{j+1})}
 \left(\frac{C_R}{2}\tau_j^2+\varepsilon_j\right).
\]
Each exponential is bounded by $e^{K_R(t_n-t_0)}$, and
$\sum_{j=0}^{n-1}\tau_j^2\leq(t_n-t_0)\tau_{\max}$. These bounds prove~\eqref{eq:ei-error}.\qed
\end{proof}
Under the stated boundedness assumption, exact initial data and exact exponential actions give first-order convergence in time. The same order holds if $\varepsilon_n\leq C_{\mathrm{eval}}\tau_n^2$, with $C_{\mathrm{eval}}$ independent of the time partition. The estimate is for a fixed spatial grid, since $C_R$ depends on $L$. An error $\delta_n$ in $\varphi_1(\tau_nL)b_n$ contributes $\tau_n\delta_n$ to the update. The output times are $t_m^{\mathrm{out}}=100+90m$ days, $m=0,\ldots,10$. These eleven times need not coincide with consecutive integration steps. In particular, for $\U^n=c\one$, \eqref{eq:ei-euler} reduces to $c^{n+1}=c+\rho\tau_n c(1-c)$. With $c=0.9$ and $\tau_n=90$ days, this gives $c^{n+1}=1.1025$. Hence exact integration of diffusion does not ensure preservation of the carrying-capacity bound by the full numerical scheme. For each mammogram, initial location $(x,y)$ and output time $t$, the computed concentrations form a tumor concentration map. 

\subsubsection{Data Generation with Exponential Integrator Solver}
For generation of the simulation dataset, we have employed a slightly modified version of the solver used in \cite{10.1007/978-3-031-97554-7_10, PABISZ2025102493, pabisz2025concurrency}.
The main modifications were to adjust the code for a 256$\times$256 grid and change the diffusion coefficients to the values presented in this work, while the rest of the solver remained the same. 
Hence, we refer to \cite{10.1007/978-3-031-97554-7_10} for the source code. For the test runs during the development and testing of our code, we have used 
workstations with Intel Core Ultra 5 245 processor, each one 
with 14 physical cores and 32 GB of RAM in DDR dual channel mode. 

For the breast tumor evolution simulations, we utilized resources of the ARES supercomputer from ACK CYFRONET, and for visualizations and some data interpretation, we have used ATHENA supercomputer from ACK CYFRONET.
We report the total computational cost values in Table \ref{tab:comp_cost} and discuss them in more detail below.
For each image in the train and test dataset, the simulations were run at 10 starting points for 10 timesteps each. In the initial run, the simulations were run on parallel using 20 CPU cores, where each simulation utilized 1 core. If a simulation crashed or exceeded the timeout limit, we recorded it in \texttt{failed\_sims.txt} and assigned the next simulation to an available core. 
After the initial run, we launched a series of correction runs on a single core. The first correction run repeated the simulations from the \texttt{failed\_sims.txt} with the same parameters but slightly larger timeout limit. Then, the following two correction runs adjusted the starting locations for the problematic simulations, pushing them 5 points closer to the center at the $y$ location(horizontal direction) while keeping the $x$ location the same. This reduced the simulation failure rate from 23.6\% to 16.5\% for train data, and from 29.2\% to 20.6\%. 
All correction runs removed the failed simulation results before re-running them to avoid data pollution. In addition, each correction run also recorded the failed simulations (\texttt{failed\_sims.txt}) and corrected simulations (\texttt{corrected\_sims.txt}) and explicitly recorded the changes to the tumor growth starting location.
The initial run used the most computational resources (584.5 CPU Hours for train, 129.2 CPU Hours for test) but was shorter in walltime compared to the following correction runs due to a high level of parallelization (HPC Efficiencies: 98.6\% for train data, 97.8\% for test data). 

Finally, after the simulation library was complete, we ran a series of data checks to ensure that all outlier simulations were recorded and would not be used in the neural network training or testing. However, these checks only documented the outlier simulations and did not delete them to ensure data integrity. The data check scripts reviewed all the simulation files for any negative values in the tumor density (later allowing a small numerical error up to $-0.1$) and for any absolute values larger than 2. The specific simulation details, such as breast image number, $x$ and $y$ location, and time step number, were then recorded and saved in \texttt{check\_negatives\_out.txt} and \texttt{check\_large\_values\_out.txt} files. Human-readable versions of these reports were also generated and are available in the dataset. 
Due to the large size of the dataset ($\simeq 100$ GB) and number of files ($>100 000$) we have also used HPC resources to compress the data in the \texttt{.zip} format, reducing the dataset to 17 GB and using 2 CPU Hours. The simulation dataset will become available at Zenodo at the time of publication.

\begin{table}[h]
\centering
\caption{Computational Cost on ARES supercomputer}
\label{tab:comp_cost}
\adjustbox{max width=\textwidth}{%
\begin{tabular}{lrrr}
\toprule
\textbf{Job Info} & \textbf{CPU Cost} & \textbf{Walltime} & \textbf{RAM} \\
\midrule
\textbf{Initial run (train)}        & 584.47 CPU Hours   & 29 hours 13 minutes         & $\simeq 22$ GB \\
\textbf{Correction runs (train)}     & 80.85 CPU Hours    & 80 hours 51 minutes         & $\simeq 1.1$ GB \\
\textbf{Initial run (test)}         & 129.24 CPU Hours   & 6 hours 28 minutes          & $\simeq 21.75$ GB \\
\textbf{Correction runs (test)}     & 20.58 CPU Hours    & 20 hours 35 minutes         & $\simeq 1.1$ GB \\
\textbf{Data checks}                & 0.82 CPU Hours     & 49 minutes                  & $\simeq 100$ MB \\
\textbf{Data Compression}           & 2 CPU Hours        & 1 hour 59 minutes           & $\simeq 100$ MB \\
\bottomrule
\end{tabular}
}
\end{table}

\subsubsection{Data Preprocessing for Attention U-Net Model}
\begin{figure}
    \centering
    \includegraphics[
        width=\textwidth,
        keepaspectratio
    ]{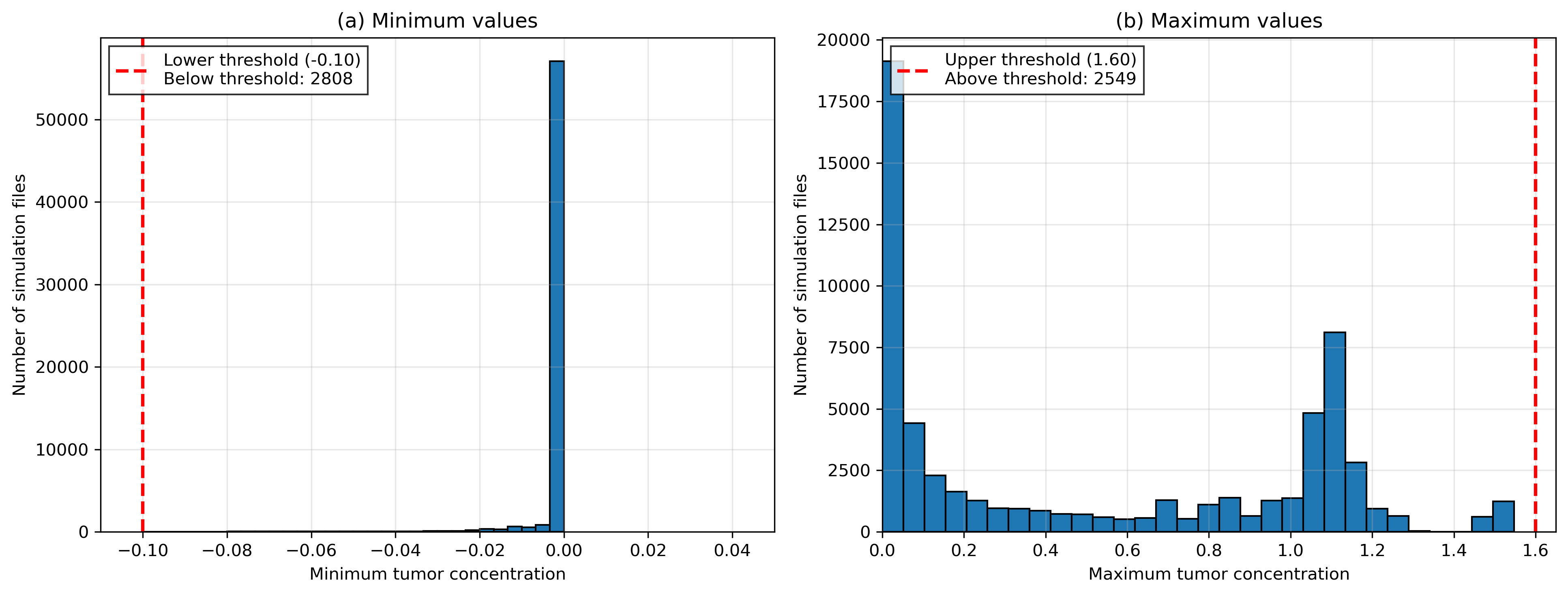}
    \caption{Distribution of the (a) minimum and (b) maximum tumor concentration values across all valid training simulation files}
    \label{fig:Trainingdistribution}
\end{figure}

A total of 73,632 simulation .dat files were generated from the training dataset folder through the Exponential integrator solver. At first stage we removed those .dat files based on spatial-location consistency. In the process of .dat files generation, some of .dat files are crashed or exceed the time limit and reported as (\texttt{failed\_sims.txt}) and again we run the failed simulation with slightly different y-coordinate , if the simulation run successfully the simulations were reassigned to their corrected coordinates while simulations generated at the original incorrect locations were discarded, if the failed simulation is not run successfully in second attempt we identify all those cases where the location are not predefined or corrected, these simulations were discarded. The total 2,263 files were removed were location are not predefined and no correction existed in the process of simulation. The \inred{remaining 71,369 .dat files were used for} further analysis. In the next step, the percentile distributions of the minimum and maximum tumor concentration values were computed to identify abnormal simulations in the training dataset. The analysis showed that 96 \% of the maximum values were less than or equal to 1.60, while 95\% of the minimum values were greater than or equal to $-$0.10. Based on these distributions, an accepted simulation range of $-$0.10 to 1.60 was selected, allowing a small tolerance for numerical undershoots and overshoots while excluding the unstable simulations. Simulation .dat files with values outside this range were considered outliers and discarded from the training dataset. Figure \ref{fig:Trainingdistribution} shows the distribution of the minimum and maximum tumor concentration values within the selected concentration range in the training dataset. 
In the third step, the files were examined for missing and non-finite values (NaN/Inf). \inred{In total, 11,541 .dat files were} removed in second and third step. The total 59,828 valid simulation files for training remained for further analysis.
To prevent data leakage, the final cleaned dataset of 59,828 samples was divided into training and validation subsets using a patient-wise splitting strategy. The 59,828 .dat files contain 355 unique patients. The training dataset was further divided into training and validation datasets at a 90:10 ratio using a patient-wise split to prevent data leakage. The training dataset comprised 53,860 samples from 319 patients, while the validation dataset contained 5,968 .dat files from 36 unique patients.

A total of 15,063 simulation .dat files were generated from the testing dataset folder through the exponential integrator solver. At first stage we removed those .dat files based on spatial-location consistency as the same process we did in the training dataset folder were some .dat files are not in there predefined corrected locations or not in the corrected simulation file so total 1054 .dat files were discarded in this step and \inred{14,009 .dat files} used for further analysis. \inred{In the} next step, the files were examined for missing and non-finite values (NaN/Inf) and out of range of .dat files. The 2519 files were removed in this step the total 11,490 .dat files for further analysis.
The testing dataset comprised 11,490 samples from 85 unique patients.
After discarding the unstable simulations from the training and testing datasets, the remaining negative concentration values between $-0.10$ and 0 were clipped to 0. The next step was to organize and store these valid simulations and their corresponding parameters in \texttt{.npy} files for training the deep learning model. For each simulation .dat file, the corresponding normalized, preprocessed \(256 \times 256\) image was stored in \texttt{X\_img}, while the associated parameters (x-coordinate \texttt{x}, y-coordinate \texttt{y}, fixed proliferation rate \texttt{($\rho$)=0.025}, and time were stored in \texttt{X\_params}. The tumor concentration map obtained from the simulation \texttt.{dat} files was stored in \texttt{Y}. To prevent data leakage, the case ID and patient ID were saved in separate arrays.
To normalize the tumor concentration target \(Y\) to the range \([0,1]\), the minimum and maximum tumor concentration values were determined using only the training samples to prevent data leakage. The obtained values were \(Y_{\min}=0\) and \(Y_{\max}=1.547\). Each tumor concentration map was then normalized using:
\begin{equation}
Y_{\mathrm{norm}} =
\frac{Y-Y_{\min}}
{Y_{\max}-Y_{\min}}  
\end{equation}

The normalized values were subsequently constrained to the range \([0,1]\).
In the next step, the parameters stored in \texttt{X\_params} were processed to generate the input channels for the Attention U-Net. First, a tumor location (starting points) map was generated from the starting coordinates $(x,y)$. A $256 \times 256$ binary map was created in which the pixel corresponding to the tumor starting location was assigned a value of 1, while all remaining pixels were assigned a value of 0.

The proliferation rate $\rho$ was fixed at 0.025 for all samples and was normalized using:
\begin{equation}
\rho_{\mathrm{norm}} =
\frac{\rho}{\rho_{\mathrm{max}}}   
\end{equation}
where $\rho_{\mathrm{max}} = 0.025$. Therefore, the normalized proliferation-rate value was equal to 1 for all samples, and this value was used to generate a $256 \times 256$ proliferation-rate map.

\begin{figure}
    \centering
    \includegraphics[
        width=\textwidth,
        keepaspectratio
    ]{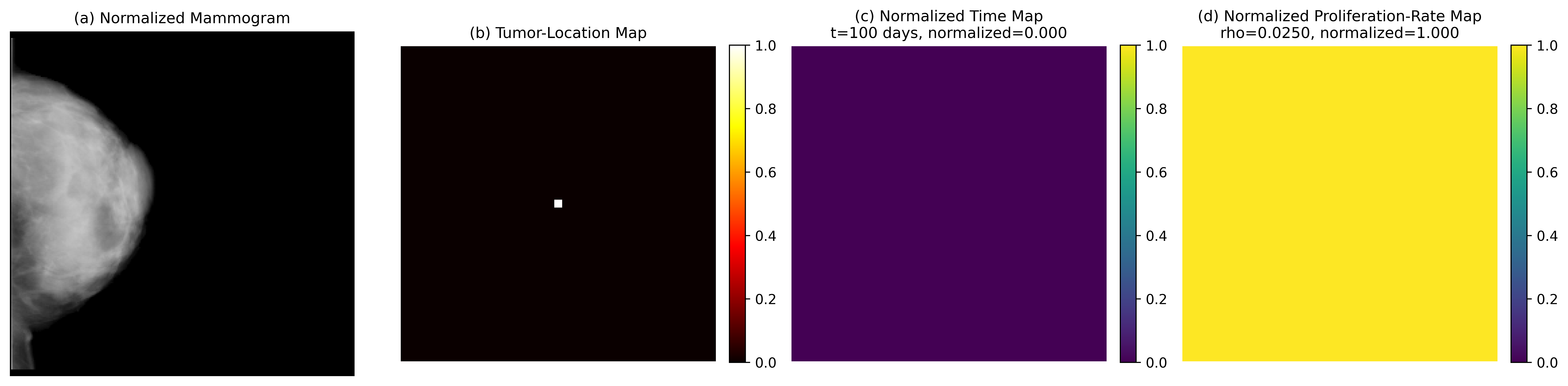}
    \caption{Input channels used for Attention U-Net model}
    \label{input_channel}
\end{figure}

The simulation time was normalized to the range $[0,1]$. A total of 11 time points were used, ranging from 100 to 1000 with a fixed interval of 90 days $\{100, 190, 280, 370, 460, 550, 640, 730, 820, 910, 1000\}$. The normalized time was calculated using
\begin{equation}
t_{\mathrm{norm}} =
\frac{t-t_{\min}}
{t_{\max}-t_{\min}}    
\end{equation}
where $t_{\min}=100$ days and $t_{\max}=1000$ days. The resulting normalized value was then used to generate a $256 \times 256$ time map for each sample.
After all normalized maps required for training the Attention U-Net were generated, the input tensor measured $256 \times 256 \times 4$, representing the four input channels. Figure \ref{input_channel} shows the input channels used for Attention U-Net training, validation and testing. These inputs were then fed into the Attention U-Net to predict the corresponding spatial tumor concentration map. 
\subsection{Attention U-Net}
U-Net is a deep learning architecture designed primarily for biomedical image segmentation and the identification of anomalies in medical imaging \cite{ronneberger2015u}. Its design features a symmetrical U-shaped framework, composed of a contracting pathway that performs hierarchical feature extraction via convolutional layers, and an expansive pathway that gradually recovers spatial resolution through transposed convolutional layers \cite{sailunaz2023brain}.

The proposed architecture adopts a symmetrical U-Net design  with an attention mechanism \cite{oktay2018attention}, comprising a four-level \inred{encoder and a corresponding four-level decoder}. Attention gates are integrated into the skip connections to refine feature propagation by \inred{highlighting} relevant information before fusion with the corresponding decoder layer. A \(256 \times 256 \times 4\) tensor serves as the network's input, containing four normalized channels: the normalized mammogram image map, \inred{an} initial-location map representing the initial tumor location, a time map, and a fixed proliferation-rate $\rho$ map. 
This multi-channel design enables the model to learn structural breast anatomy with the spatiotemporal parameters associated with breast tumor growth. The encoder consists of four sequential convolutional blocks followed by a bottleneck layer. The number of feature channels progressively increases across the encoder, starting from 32 and increasing to 64, 128, and 256, before reaching 512 at the bottleneck. Each encoder block contains two \(3 \times 3\) convolutional layers, each followed by a batch normalization and ReLU activation function, to extract increasingly complex features. A \(2 \times 2\) max-pooling operation is subsequently applied to reduce the spatial dimensions. Consequently, the downsampling through max pooling layers progressively decreases the spatial resolution of feature-map  from \(256 \times 256\) to \(128 \times 128\), \(64 \times 64\), \(32 \times 32\), and finally \(16 \times 16\) at the bottleneck.
To reconstruct full resolution, bilinear up-sampling was applied on a decoder block to increase the spatial dimensions of feature maps followed by a \(3 \times 3\) convolutional \inred{layers}. In contrast to the standard U-Net, this architecture avoids direct skip concatenation with the corresponding decoder feature, an attention gate is inserted at each connection. \inred{Each} attention gate \inred{combines encoder features} with decoder gating signal to highlight significant regions and ignore less informative background features before concatenation. The attention refined encoder features are then concatenated with the decoder feature, and further passed  through two \(3 \times 3\) convolutional layer with batch normalization and ReLU activation function.  
The decoder sequentially recovers the spatial resolution to match the input size, while the number of feature channels is gradually reduced from 256 down to 128, 64 and 32. At the output stage, a \(1 \times 1\) convolutional layer combines the 32 feature maps at each pixel into a single output channel prediction. A sigmoid activation function normalizes the predicted tumor concentrations to a $[0,1]$ range generating the final tumor growth map at the corresponding time step.

\begin{figure}
    \centering
    \includegraphics[
        width=\textwidth,
        keepaspectratio
    ]{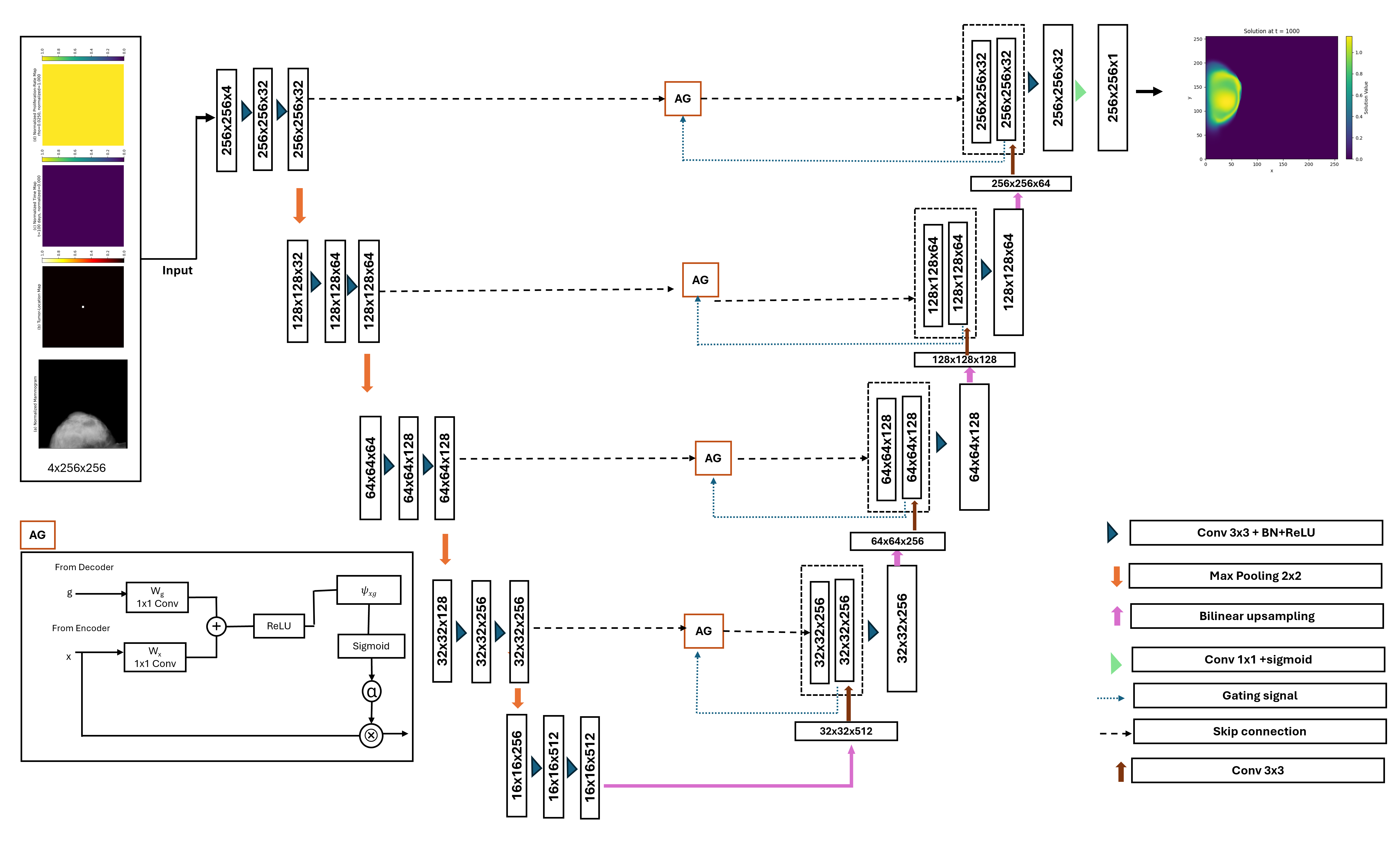}
    \caption{ \inred{Architecture of the proposed Attention U-Net}}
    \label{fig:attention workflow}
\end{figure}

The figure \ref{fig:attention workflow} shows the attention U-net workflow.
In deep learning-based medical image segmentation, attention mechanisms are widely regarded to enhance the model’s ability to suppress irrelevant or noisy information while directing greater attention toward clinically significant regions, such as tumor boundaries. By dynamically weighting spatial and channel-wise features, attention modules sharpen segmentation performance and especially valuable when handling the wide variability in tumor size, shape, and intensity which is commonly valuable in mammography images.
\section{Results and Discussion}
\begin{figure}
    \centering
    \includegraphics[
        width=\textwidth,
        keepaspectratio
    ]{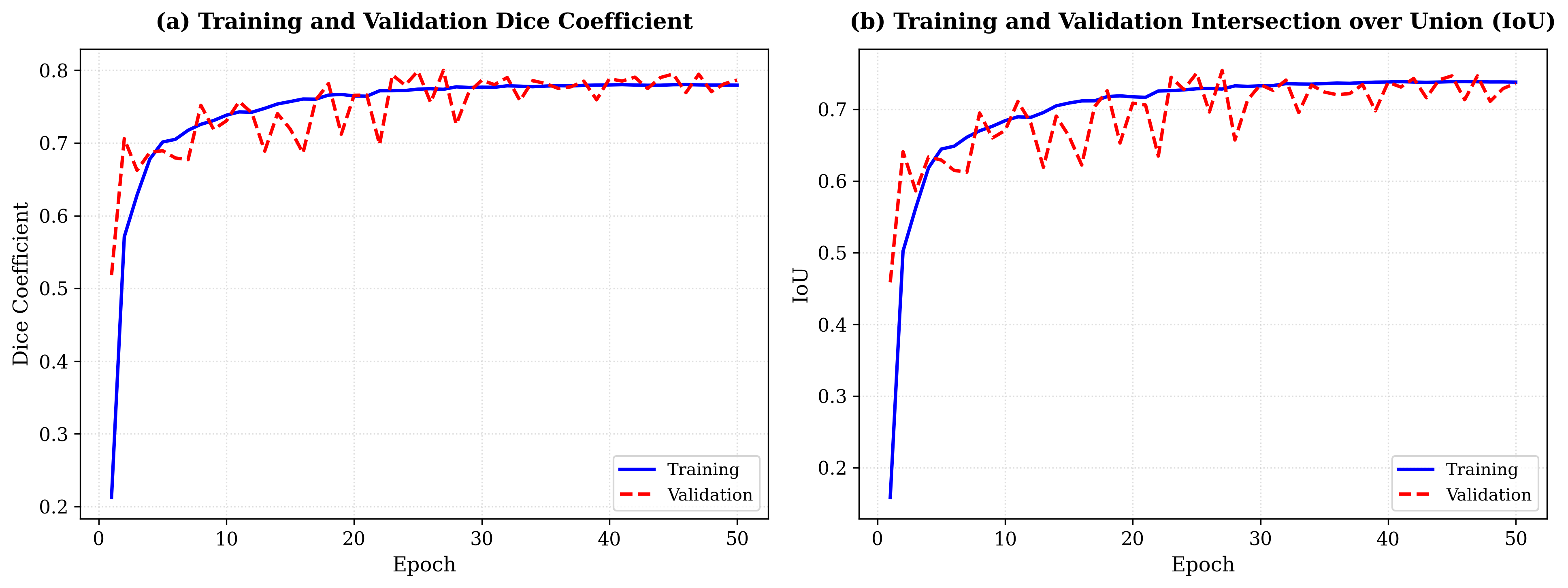}
    \caption{Training and Validation Performance: (a) Dice curves (b) IOU curves.}
    \label{curve}
\end{figure}

\begin{figure}
    \centering
    \includegraphics[
        width=\textwidth,
        keepaspectratio
    ]{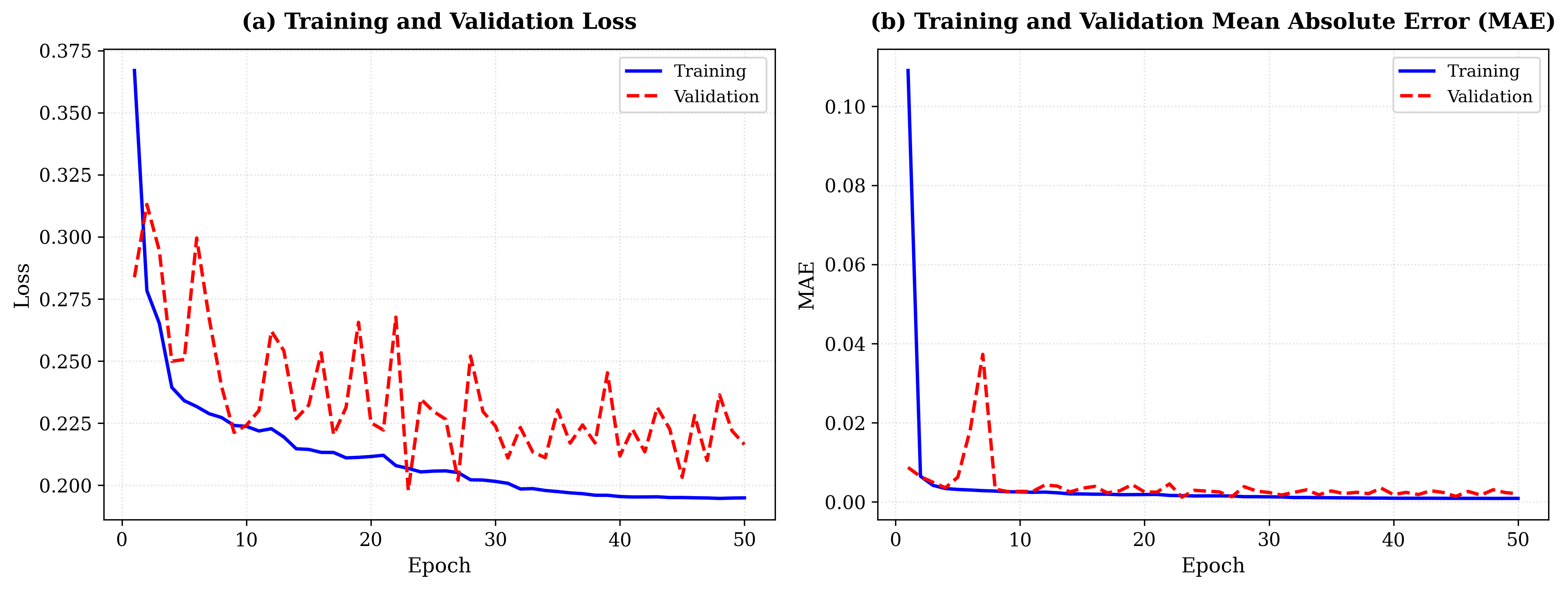}
    \caption{Training and Validation Error analysis: (a) Loss curves (b) MAE curves.}
    \label{lossmaecurve}
\end{figure}

The proposed Attention U-Net model \inred{was trained using the} AdamW optimizer, starting with a learning rate of \(5 \times 10^{-4}\) and a weight decay of \(1 \times 10^{-4}\). The proposed model was trained for 50 epochs with the batch size of 32. To adjust the learning rate a ReduceLROnPlateau scheduler was used, which monitored the validation loss and reduced the learning rate by a factor of 0.5 if no improvement occurred for three consecutive epochs and down to a minimum value of \(1 \times 10^{-6} \).
We evaluated two regression loss approaches to determine the most suitable loss function for continuous breast tumor-concentration map. In the first experiment, the regression loss \(L_{\mathrm{reg}}\) is calculated using weighted MSE and weighted L1 \inred{losses}. The \(L_{\mathrm{reg}}\) is computed using:
\begin{equation}
L_{\mathrm{reg}} = 0.7L_{\mathrm{MSE}} + 0.3L_{\mathrm{L1}}
\end{equation}
This \(L_{\mathrm{reg}}\) was then combined with soft Dice loss \(L_{\mathrm{Dice}}\) to improve the overlap between the predicted and target tumor regions and a false-positive penalty loss \(L_{\mathrm{FP}}\) to reduce unwanted predictions in the background. The total loss \(L_{\mathrm{total}}\) is computed using:
\begin{equation}
L_{\mathrm{total}}
=
0.60L_{\mathrm{reg}}
+
0.25L_{\mathrm{Dice}}
+
0.15L_{\mathrm{FP}}
\end{equation}
After each batch, the total loss was used to update the model weights through backpropagation using the AdamW optimizer during the Attention U-net training.
\newline In the second experiment, the weighted \inred{Smooth L1 loss \(L_{\mathrm{SmoothL1}}\) was used as a regression loss instead of using the combination of weighted MSE and L1 losses}. A value of \(\beta = 0.02\) is used to decide the when the \inred{\(L_{\mathrm{SmoothL1}}\)} loss behaves as quadratic like MSE or Linear like  L1. To calculate the \inred{\(L_{\mathrm{SmoothL1}}\) the absolute error were calculated for each pixel, if the absolute error is greater than or equal to} 0.02 then the \(L_{\mathrm{SmoothL1}}\) is calculated using:
\begin{equation}
\inred{{|e|-\frac{\beta}{2}}}   
\end{equation}
if the value is smaller than 0.02 the \inred{\(L_{\mathrm{SmoothL1}}\)} is calculated using:
\begin{equation}
\frac{|e|^2}{2\beta}  
\end{equation}
Through this process we find the \inred{\(L_{\mathrm{SmoothL1}}\)} and then combined with \(L_{\mathrm{Dice}}\) to improve the overlap between the predicted and target tumor regions and a \(L_{\mathrm{FP}}\) to reduce unwanted predictions in the background.
 The \(L_{\mathrm{total}}\) is calculated in second experiment by using:
\begin{equation}
L_{\mathrm{total}}
=
\inred{0.60L_{\mathrm{SmoothL1}}}
+
0.25L_{\mathrm{Dice}}
+
0.15L_{\mathrm{FP}}
\end{equation}
The performance of two loss functions was compared using some evaluation metrics. 
In the first experiment based on weighted regression loss we achieved the best model on epoch 11 based on validation loss of  0.19, \inred{validation} Dice of 0.78, \inred{validation} IOU of 0.73 and \inred{validation} MAE \inred{of} 0.001.
In the second experiment based on weighted \inred{Smooth L1 loss} we achieved the best model on epoch 23 based on validation loss of 0.19, \inred{validation} Dice of 0.79, \inred{validation} IOU of 0.74 and \inred{validation} MAE \inred{of} 0.001. Based on all the above evaluation metrics, the \inred{Smooth L1 loss} showed the improved validation performance compared with the weighted regression loss model. The weighted \inred{Smooth L1 loss} configuration was selected to test the model on unseen testing dataset. The selected model achieved the test Loss of 0.20, accuracy of 0.99, Precision of 0.78, Recall of 0.80, F1-score and Dice coefficient of 0.77, IoU of 0.73 and MAE \inred{of} 0.001. Figure \ref{curve}a shows the training and validation Dice of selected model and Figure \ref{curve}b shows the training and validation IOU of selected model.
Figure \ref{lossmaecurve}a shows the training and validation loss of selected model and Figure \ref{lossmaecurve}b shows the training and validation MAE of selected model.
 \section{Explainable AI for Medical \inred{Image Interpretation}}
 Artificial Intelligence, specifically Deep Learning models is rapidly evolving to transform healthcare but faces interpretability challenges due to their complexity and “black-box” nature. In intelligent systems, understanding the reasoning behind AI decisions is as critical as ensuring performance and accuracy. A primary challenge in AI, particularly in fields such as healthcare that demand high accuracy, is the lack of transparency and explainability. 
\inred{Explainability approaches are   particularly important in the healthcare sector, where AI systems are being utilized for disease diagnosis, treatment and planning \cite{khan2026artificial}}. In healthcare, where clinical decisions carry significant risks, transparency in AI systems is critical to ensuring patient safety and trust. Explainable artificial intelligence addresses these challenges by offering clear and interpretable insights into decision making processes of AI systems.
\subsection{Layer-wise Class Activation Mapping}
\begin{figure}
    \centering
    \includegraphics[width=0.9\textwidth]{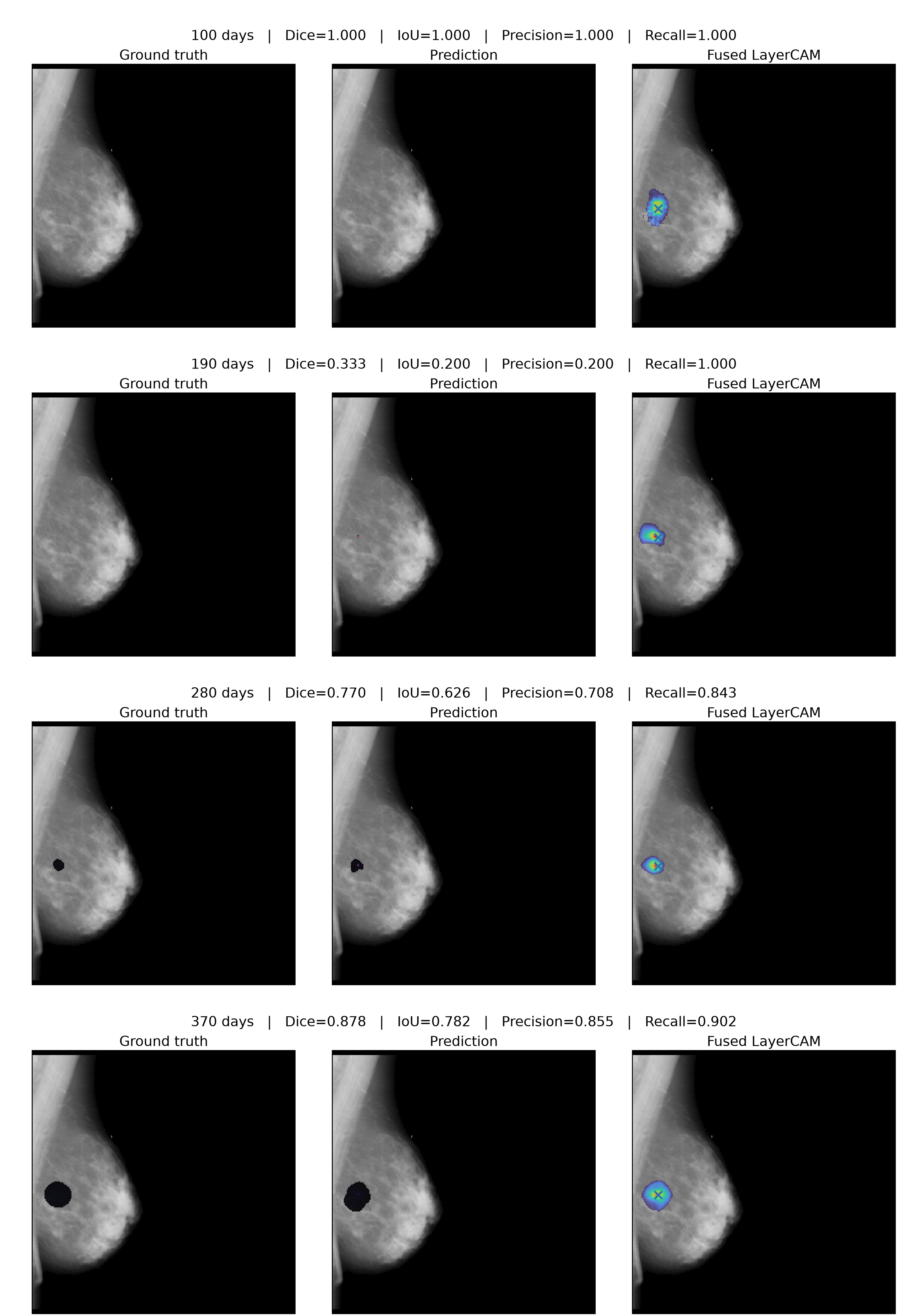}
    \caption{LayerCAM visualization of the Attention U-Net including initial Preprocessed image, ground-truth, predicted tumor region and activation maps. Example 1, part 1/3.}
    \label{layercam1a}
\end{figure}

To enhance the interpretability of the proposed Attention U-Net model , a visual interpretability analysis was performed using \inred{LayerCAM}. LayerCAM was applied to identify the spatial regions that contributed most strongly to the model’s predicted tumor concentration. LayerCAM was applied across multiple layers of the Attention U-Net to visualize spatial relevance at different levels of feature representation, from lower-level to more refined and high-level features. For each image, LayerCAM uses the feature activations and their corresponding positive gradients across all the selected encoder and decoder layers to generate the layer specific spatial relevance maps and these maps are then fused to generate a single spatial relevance map. The representative \inred{fused} LayerCAM visualizations \inred{are} presented in Figures \ref{layercam1a}-\ref{layercam2c}.  Fused LayerCAM analysis revealed that the model primarily focused on tumor-related regions, suggesting that the learned features were spatially correlated with the predicted tumor-concentration maps.
\begin{figure}
    \centering
    \includegraphics[width=0.9\textwidth]{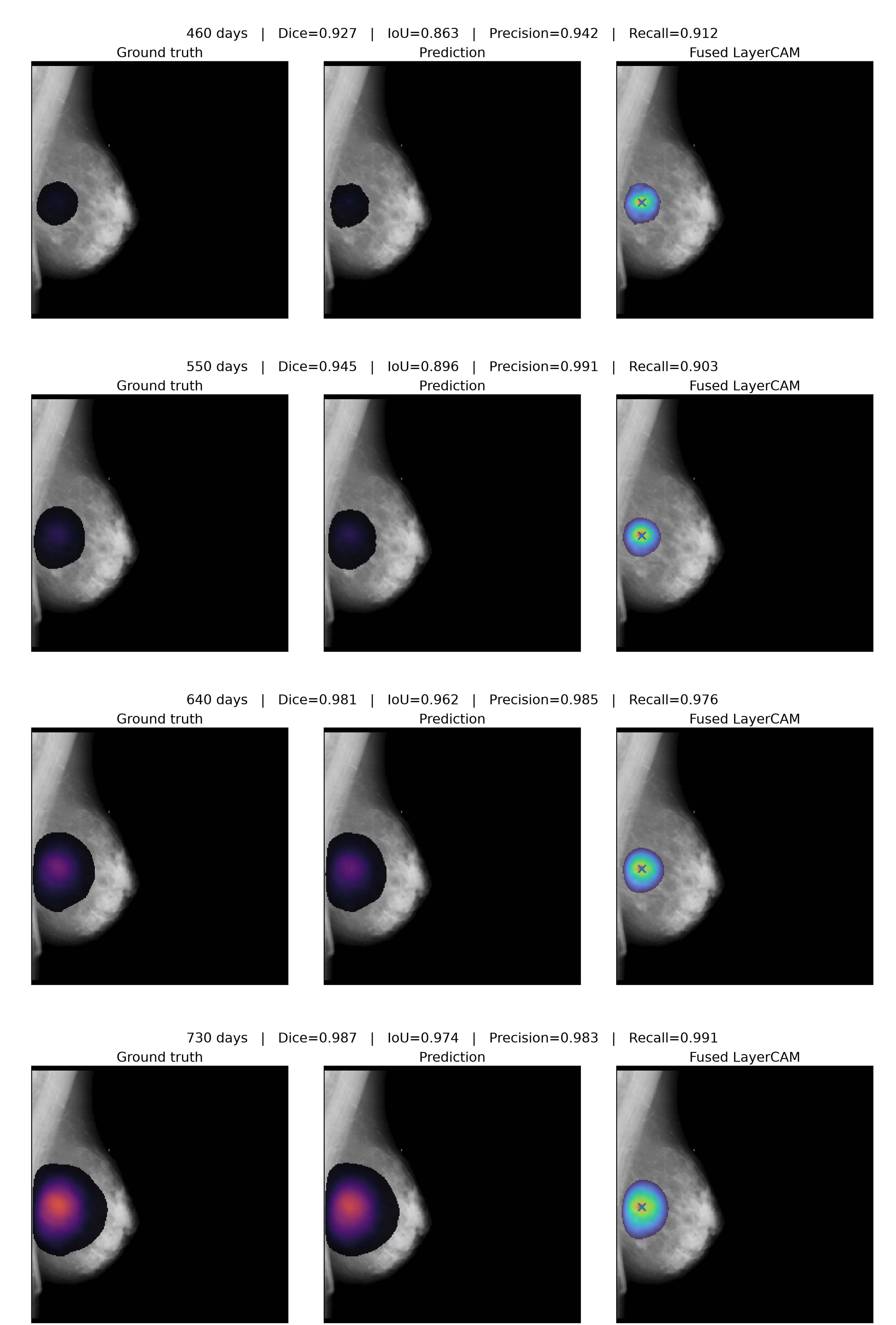}
    \caption{LayerCAM visualization of the Attention U-Net including initial Preprocessed image, ground-truth, predicted tumor region and activation maps. Example 1, part 2/3.}
    \label{layercam1b}
\end{figure}
\begin{figure}
    \centering
    \includegraphics[width=0.9\textwidth]{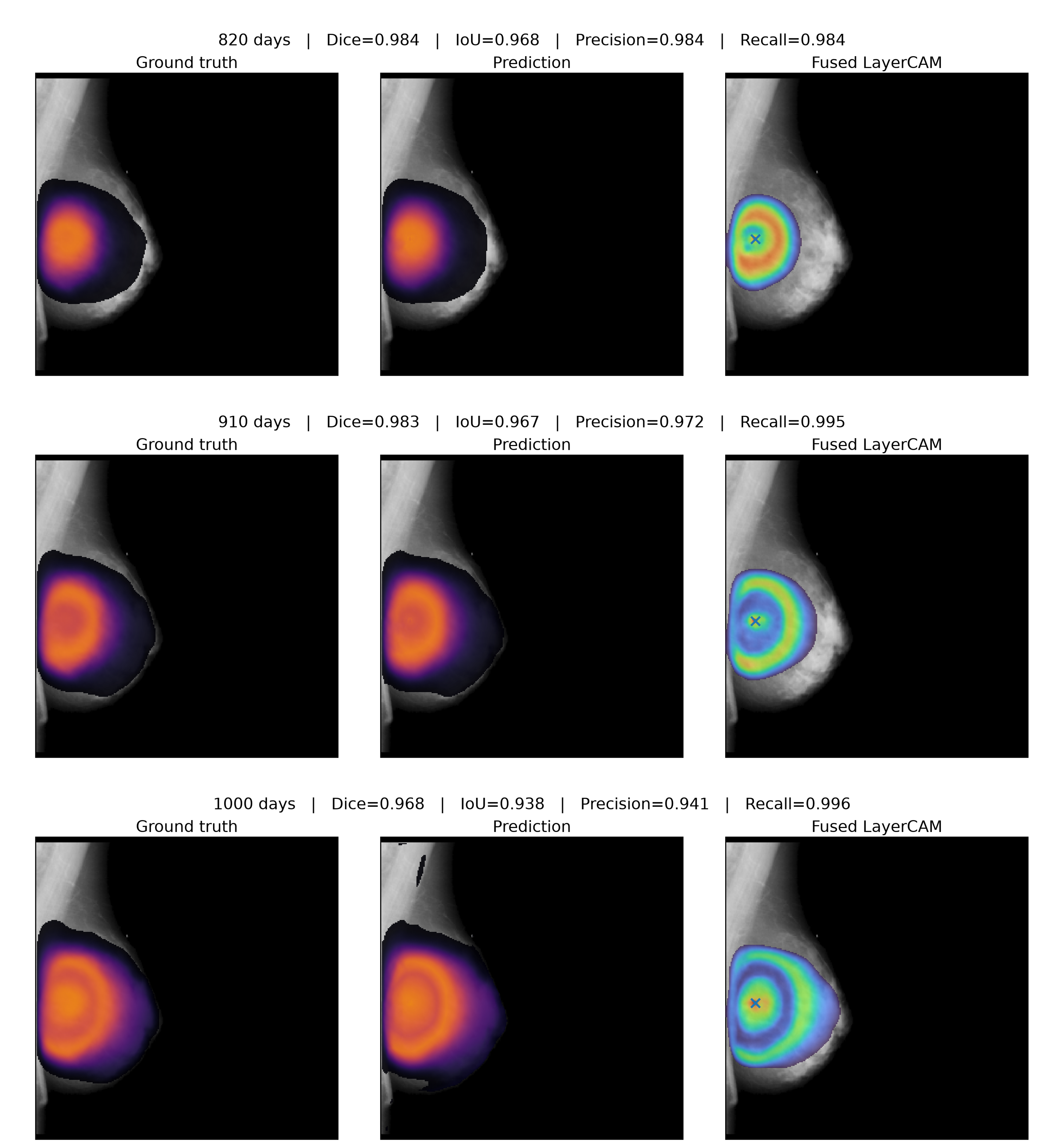}
    \caption{LayerCAM visualization of the Attention U-Net including initial Preprocessed image, ground-truth, predicted tumor region and activation maps. Example 1, part 3/3.}
    \label{layercam1b}
\end{figure}

\begin{figure}
    \centering
    \includegraphics[width=0.9\textwidth]{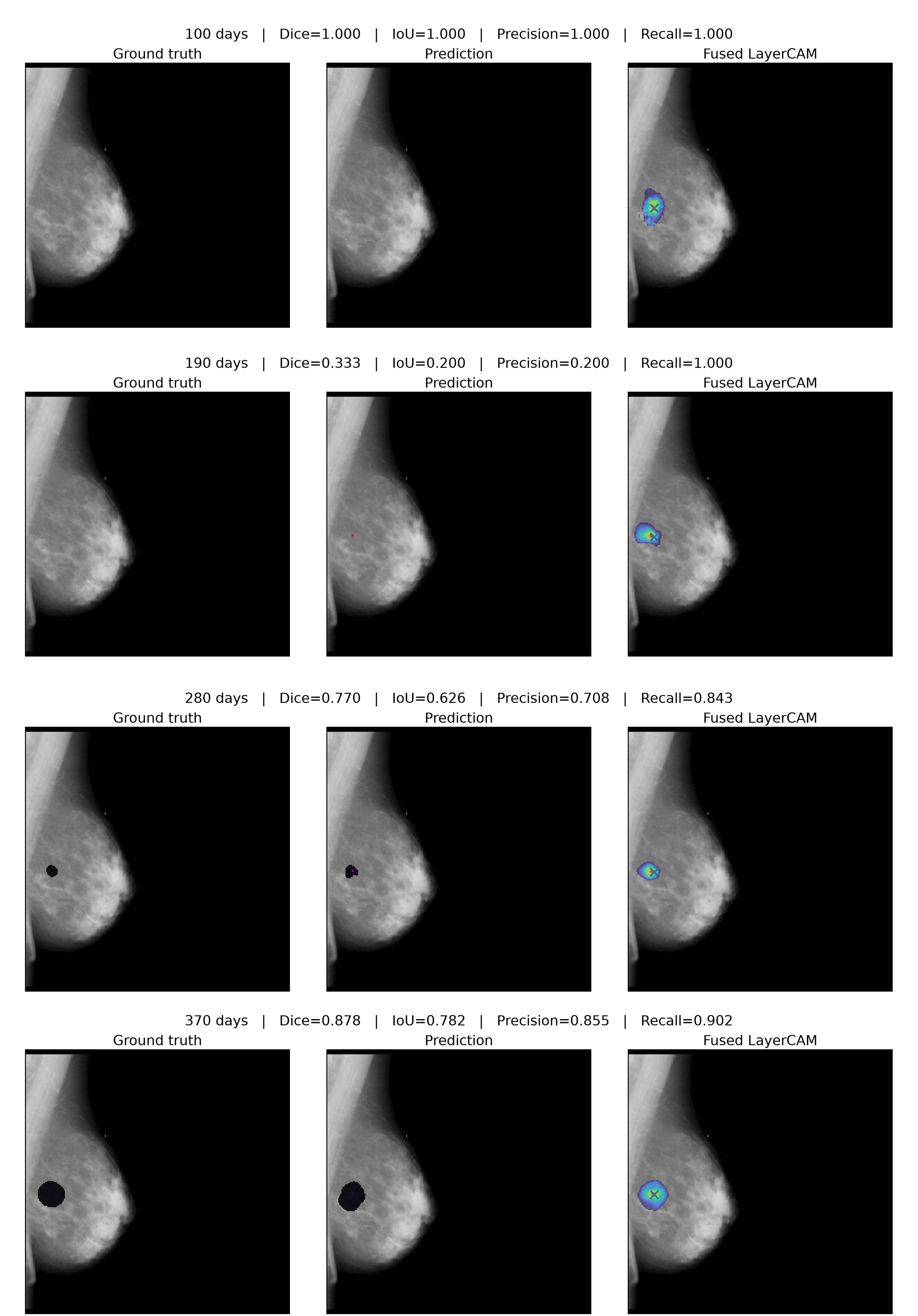}
    \caption{LayerCAM visualization of the Attention U-Net including initial Preprocessed image, ground-truth, predicted tumor region and activation maps. Example 2, part 1/3.}
    \label{layercam2a}
\end{figure}
\begin{figure}
    \centering
    \includegraphics[width=0.9\textwidth]{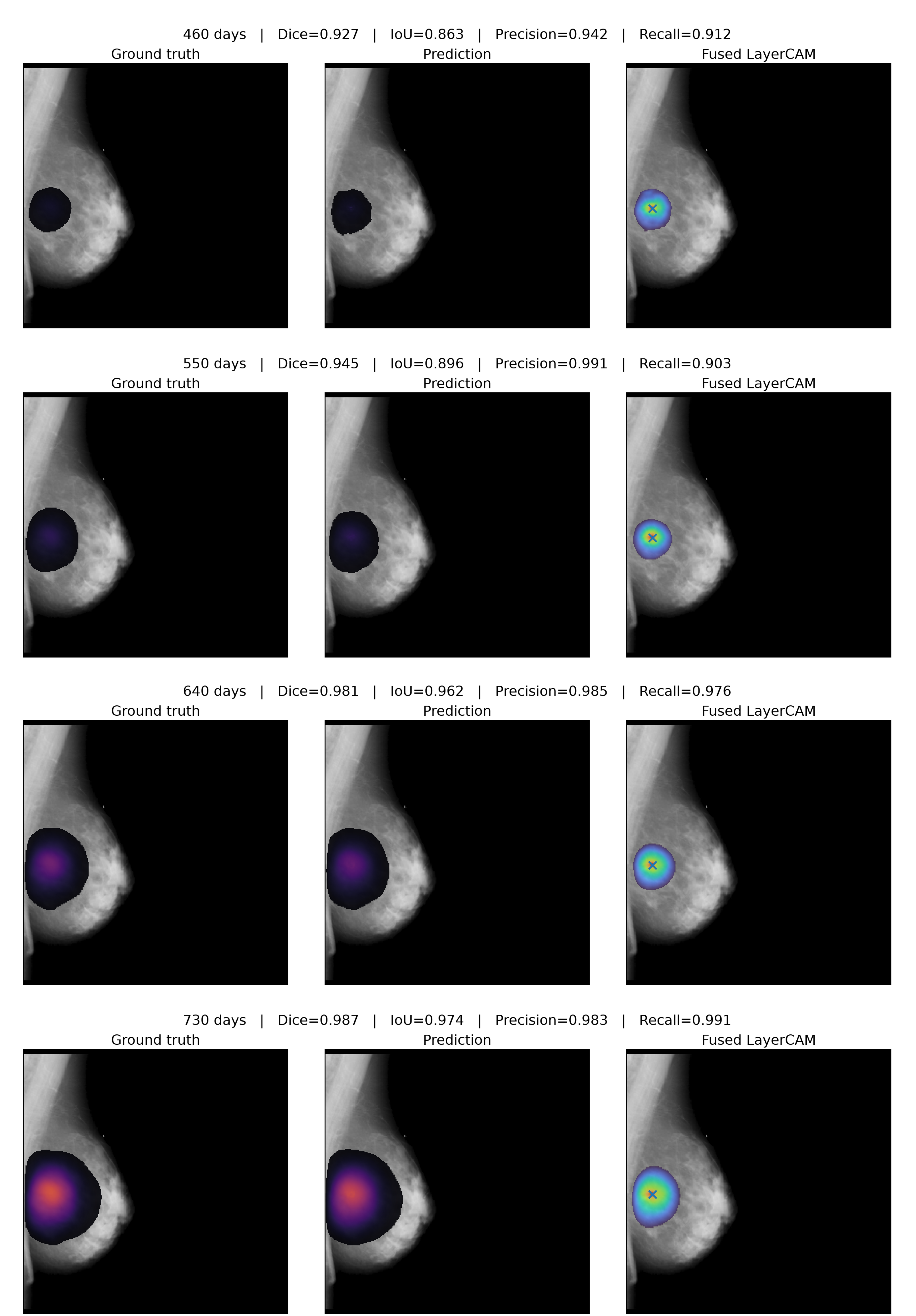}
    \caption{LayerCAM visualization of the Attention U-Net including initial Preprocessed image, ground-truth, predicted tumor region and activation maps. Example 2, part 2/3.}
    \label{layercam2b}
\end{figure}
\begin{figure}
    \centering
    \includegraphics[width=0.9\textwidth]{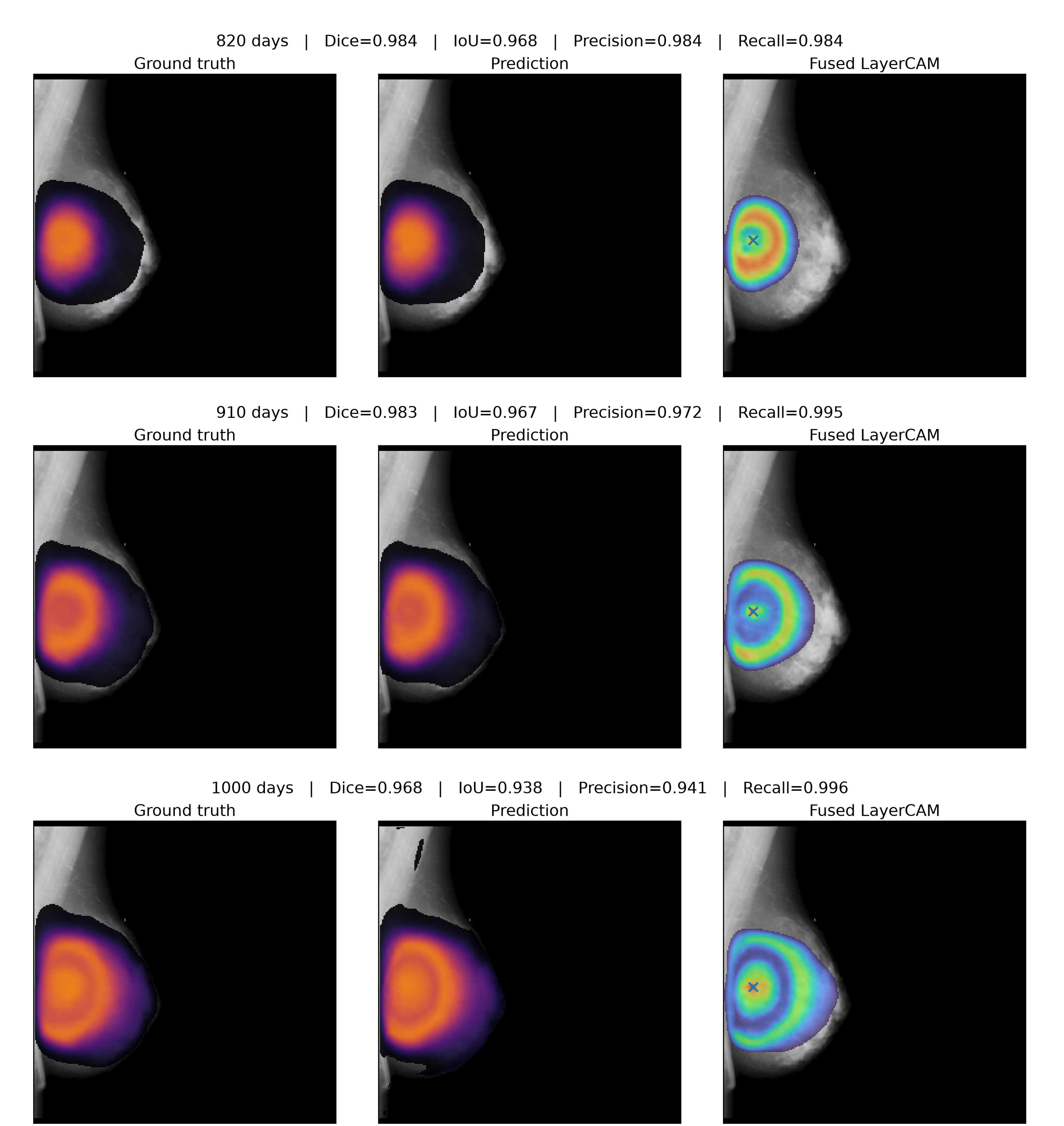}
    \caption{LayerCAM visualization of the Attention U-Net including initial Preprocessed image, ground-truth, predicted tumor region and activation maps. Example 2, part 3/3.}
    \label{layercam2c}
\end{figure}
\section{Conclusion}
In this study, we demonstrate that a deep learning model, Attention U-Net can effectively learn spatiotemporal breast tumor growth patterns from a tumor concentration maps generated by Fisher-KPP reaction diffusion equation. The proposed framework combines mammographic information with initial tumor location, proliferation rate, and various time steps to predict continuous tumor growth maps. Patient-wise data splitting ensured independent evaluation without patient-level information leakage. Furthermore, LayerCAM analysis provided spatial insight into the image regions contributing to the predicted tumor growth patterns. The findings further indicate that, once trained on simulation generated data, the deep learning model can predict tumor-growth patterns without the need for repeated numerical simulation for each new input which reducing the computational cost associated with conventional mathematical modeling.
\section{Future Direction}
Despite its promising performance, the proposed framework has several limitations. First, the current framework uses a fixed tumor proliferation rate $\rho$. In future work, we will evaluate the proposed model using different proliferation rates and investigate the influence of additional biological parameters on breast tumor growth prediction model. 
Another possible future work direction is to use the three-dimensional exponential integrators solver to generate a dataset for training of the neural network predictions of the breast tumor growth in three dimensions based on 3D imaging data.
We will also evaluate the simulation dataset to others deep learning models to improve the evaluation metrics.
Alternative future direction is to develop the alternating directions solver \cite{LOS2020213} for the tumor growth Fisher-KPP equations preserving linear computational cost and using it for training the neural networks. Fast linear computational cost solvers are particularly important for three-dimensional applications \cite{LOS20191}. The linear cost alternating directions solvers can be also parallelized in hybrid architectures \cite{Wozniak2017ParallelFastIsogeometric} to reduce the off-line cost.




\section*{Acknowledgments}
This work of Maciej Paszy\'nski was supported by the National Science Centre (NCN), Poland, under grant OPUS-29, DEC-2025/57/B/ST6/04377.
The work of Askold Vilkha, Elías Carú, and Judit Muñoz-Matute has received funding from the European Union's Horizon Europe research and innovation program under the Marie Sklodowska-Curie grant agreement No 101119556. 
We gratefully ACKnowledge the Polish high-performance computing infrastructure PLGrid (HPC Center: ACK Cyfronet AGH) for providing computer facilities and support within computational grants no. PLG/2025/018925 and no. PLG/2026/019371.
The authors are grateful for the support from the funds that the Polish Ministry of Science and Higher Education assigned to AGH University of Krakow. The work is supported by the “Excellence initiative - research university” for AGH University of Krakow.

\section*{Declaration of competing interest}
The authors declare that they have no known competing financial
interests or personal relationships that could have appeared to influence the work reported in this paper.

\section*{Author Contributions}
\credit{Sobia Dastgeer}{Conceptualization, Investigation, Methodology, Writing -- original draft, Formal analysis}
\credit{Askold Vilkha}{Data curation, Investigation, Methodology, Writing -- review \& editing}
\credit{Povilas Treigys}{Investigation, Visualization, Writing -- review \& editing}
\credit{Elias Caru}{Methodology, Writing -- review \& editing}
\credit{Judit Munoz-Matute}{Methodology, Writing -- review \& editing}
\credit{Maciej Paszynski}{Supervision, Methodology, Software, Writing -- original draft, Writing -- review \& editing}

\insertcreditsstatement
\bibliographystyle{cas-model2-names}

\bibliography{cas-refs}



\end{document}